%% file: 0_root.tex
\documentclass[letterpaper, 10 pt, conference]{ieeeconf}  

\IEEEoverridecommandlockouts                              

\usepackage{graphicx}
\usepackage{hyperref}
\usepackage{booktabs}
\usepackage{multirow}
\usepackage{siunitx}
\usepackage{xcolor}
\usepackage{etoolbox}
\robustify\bfseries
\usepackage[table]{xcolor} 

\usepackage{tikz}
\usepackage{xcolor}
\usetikzlibrary{shapes.geometric, shapes.callouts, arrows.meta, positioning, fit, backgrounds, shadows}

\definecolor{tablecolor}{RGB}{240,240,235}
\definecolor{boxblue}{RGB}{52,120,210}
\definecolor{boxbluelt}{RGB}{220,235,251}
\definecolor{boxbluemed}{RGB}{181,212,244}
\definecolor{canamber}{RGB}{250,199,117}
\definecolor{canamberdk}{RGB}{186,117,23}
\definecolor{canamberlt}{RGB}{250,238,218}
\definecolor{applered}{RGB}{247,193,193}
\definecolor{applereddk}{RGB}{163,45,45}
\definecolor{applereddkk}{RGB}{121,31,31}
\definecolor{applereddm}{RGB}{240,149,149}
\definecolor{leafgreen}{RGB}{151,196,89}
\definecolor{leafgreendk}{RGB}{59,109,17}
\definecolor{breadwarm}{RGB}{239,159,39}
\definecolor{breadlt}{RGB}{250,199,117}
\definecolor{eggcream}{RGB}{241,239,232}
\definecolor{eggborder}{RGB}{95,94,90}
\definecolor{chipgreen}{RGB}{234,243,222}
\definecolor{chipgreendk}{RGB}{59,109,17}
\definecolor{agentbg}{RGB}{248,248,246}
\definecolor{agentborder}{RGB}{200,198,192}
\definecolor{robotblue}{RGB}{55,138,221}
\definecolor{thoughtbg}{RGB}{255,255,255}
\definecolor{openaiblack}{RGB}{32,32,32}
\definecolor{gemblue}{RGB}{66,133,244}
\definecolor{gemred}{RGB}{234,67,53}
\definecolor{gemyellow}{RGB}{251,188,5}
\definecolor{gemgreen}{RGB}{52,168,83}
\definecolor{claudecoral}{RGB}{216,90,48}
\definecolor{seqbg}{RGB}{245,245,242}
\definecolor{captioncolor}{RGB}{90,88,84}

\title{\LARGE \bf How Do Large Language and Vision-Language Models Pack a Box? Evaluating AI Models for Grocery Packing Sequences}

\author{Nuno Ferreira Duarte \and José Santos-Victor 
\thanks{*Corresponding author: Nuno Ferreira Duarte.}
\thanks{Vislab, ISR-Lisboa, Instituto Superior T\'{e}cnico, Universidade de Lisboa, Portugal. Email:{\tt\small$\{$nferreiraduarte, jasv$\}$@isr.tecnico.ulisboa.pt}} %
\thanks{This work was supported by the LARSyS FCT funding 10.54499/UIDB/50009/2020, the Lisbon ELLIS unit, by the Portuguese Recovery and Resilience Plan through project C645008882- 00000055 (Center for Responsible AI), and the AI.PackBot project funded by MPR-2023-12- SACCCT.}
}

\begin{document}

\maketitle
\thispagestyle{empty}
\pagestyle{empty}

\begin{abstract}

If robots are to succeed in our world they must understand human implicit principles, to avoid costly errors.
Even simple tasks like grocery packing require decision-making grounded in human preferences. 
In this paper, we evaluate the ability of Large Language Models and Vision-Language Models from three major AI providers (OpenAI's GPT, Google's Gemini, and Anthropic's Claude) to perform human-like packing sequences in a grocery task. We benchmark these models output across three prompt modalities: (i) text-only, providing an unordered list of grocery items; (ii) image-only, providing a top-down view of the items and box; and (iii) combined image and text. We analyse which items models tend to place first and last, how closely their sequences align with human preferences, and the degree to which models hallucinate non-existent objects when item lists are not explicitly provided. 
We identify three cross-cutting findings relevant to deployment: (i) frontier models partially replicate human packing heuristics at a global level but exhibit systematic failures at sequence boundaries; (ii) visual input improves performance for capable models but actively degrades it for weaker ones, revealing a capability asymmetry with implications for robust deployment; and (iii) output reliability and sequencing quality are independent dimensions, both of which must be evaluated for real-world integration. These findings suggest that while LLMs and VLMs offer a promising foundation for implicit task planning in humanoid systems, constraint enforcement and human oversight remain essential for physical safety. 

\end{abstract}

\input{1_intro.tex}

\input{2_related_work}

\input{3_methodology}

\input{4_experiments.tex}

\input{5_conclusion.tex}


\bibliographystyle{ieeetr}
\bibliography{refs}

\end{document}

%% file: 1_intro.tex
\section{Introduction}
\label{sec:introduction}

The rapid push toward automation, fueled by the AI revolution and labor shortages, will bring robots and intelligent agents into everyday human environments. Yet, tasks that appear trivial, such as packing groceries, rely on sophisticated, implicit human reasoning about object type, size, fragility, rigidity/softness, among other nuances. Failure to capture these heuristics can lead to inefficient and undesired outcomes (low customer satisfaction). When humans are asked to pack a set of grocery items, most people have intuitions: heavy and rigid items such as cans and bottles are placed first to form a stable base, while fragile and light items such as eggs, bread, or fruits are reserved for the top. This implicit ordering reflects a rich combination of physical reasoning, common sense, and heuristics \cite{santos2024learning}. Humans will expect that robots, specially humanoids, possess such reasoning when performing these tasks.

The release of Large Language Models (LLMs) and Vision-Language Models (VLMs), has resulted in a growing interest in whether these systems can serve as planners or assistants in physical, real-world tasks~\cite{ahn2022can, huang2022language}. Box-packing and object sequencing represent an ideal testbed for such evaluation. The task is well-defined, the ground truth can be collected from humans, and it requires non-trivial reasoning that goes beyond simple retrieval. 

\begin{figure}[t]
\centering
\resizebox{\columnwidth}{!}{%
\begin{tikzpicture}[
  font=\small\sffamily,
  >=Stealth,
  every node/.style={inner sep=0pt},
  line cap=round, line join=round
]

\node[font=\footnotesize\sffamily\itshape, text=gray] at (2.2,0.3)  {Input scene};
\node[font=\footnotesize\sffamily\itshape, text=gray] at (8.5,0.3)  {AI model};
\node[font=\footnotesize\sffamily\itshape, text=gray] at (14.5,0.3) {Packing sequence};
\draw[gray!40, thin] (0.1,0.1) -- (4.3,0.1);
\draw[gray!40, thin] (6.0,0.1) -- (11.0,0.1);
\draw[gray!40, thin] (12.0,0.1) -- (17.1,0.1);

\fill[tablecolor, rounded corners=4pt]
  (0.2,-0.2) rectangle (4.2,-3.4);
\draw[gray!35, thin, rounded corners=4pt]
  (0.2,-0.2) rectangle (4.2,-3.4);
\fill[gray!25, rounded corners=2pt] (0.2,-3.4) rectangle (4.2,-3.55);
\fill[gray!20, rounded corners=1pt] (0.4,-3.55) rectangle (0.55,-4.2);
\fill[gray!20, rounded corners=1pt] (3.85,-3.55) rectangle (4.0,-4.2);

\fill[boxbluelt, rounded corners=2pt] (2.6,-0.55) rectangle (4.0,-1.8);
\draw[boxblue, line width=0.6pt, rounded corners=2pt] (2.6,-0.55) rectangle (4.0,-1.8);
\fill[boxbluemed]  (2.6,-0.55) -- (2.15,-0.95) -- (2.15,-2.15) -- (2.6,-1.8) -- cycle;
\draw[boxblue, line width=0.5pt] (2.6,-0.55) -- (2.15,-0.95) -- (2.15,-2.15) -- (2.6,-1.8);
\node[font=\scriptsize\sffamily, text=boxblue] at (3.3,-1.2) {box};
\fill[boxbluelt!80] 
  (2.6,-1.8) -- (4.0,-1.8) -- (3.55,-2.2) -- (2.15,-2.2) -- cycle;
\draw[boxblue, line width=0.5pt] 
  (2.6,-1.8) -- (4.0,-1.8) -- (3.55,-2.2) -- (2.15,-2.2) -- cycle;
\fill[canamberdk] (0.6,-0.55) ellipse (0.35 and 0.13);
\fill[canamberlt] (0.25,-0.55) rectangle (0.95,-1.22);
\fill[canamberdk] (0.6,-1.22) ellipse (0.35 and 0.13);
\fill[canamberdk!60] (0.25,-0.55) rectangle (0.95,-0.68);
\draw[canamberdk, line width=0.5pt] (0.25,-0.55) rectangle (0.95,-1.22);
\draw[canamberdk, line width=0.5pt] (0.6,-0.55) ellipse (0.35 and 0.13);
\draw[canamberdk, line width=0.5pt] (0.6,-1.22) ellipse (0.35 and 0.13);
\node[font=\tiny\sffamily, text=canamberdk!80!black] at (0.60,-0.92) {can};

\fill[applered]    (1.75,-1.1) ellipse (0.42 and 0.38);
\fill[applereddm]  (1.75,-0.92) ellipse (0.30 and 0.22);
\draw[applereddk, line width=0.5pt] (1.75,-1.1) ellipse (0.42 and 0.38);
\draw[brown!60!black, line width=0.8pt, line cap=round]
  (1.75,-0.72) .. controls (1.78,-0.58) .. (1.81,-0.50);
\fill[leafgreen, rotate around={-20:(1.90,-0.50)}]
  (1.90,-0.50) ellipse (0.14 and 0.08);
\draw[leafgreendk, line width=0.3pt, rotate around={-20:(1.90,-0.50)}]
  (1.90,-0.50) ellipse (0.14 and 0.08);
\node[font=\tiny\sffamily, text=applereddkk] at (1.75,-1.56) {apple};

\fill[breadlt, rounded corners=5pt] (0.3,-2.05) rectangle (1.4,-2.6);
\fill[breadwarm] (0.85,-2.05) ellipse (0.40 and 0.16);
\draw[canamberdk, line width=0.5pt, rounded corners=5pt] (0.3,-2.05) rectangle (1.4,-2.6);
\node[font=\tiny\sffamily, text=canamberdk!80!black] at (0.85,-2.38) {bread};

\fill[chipgreen]
  (1.55,-2.0) -- (1.90,-2.0) -- (1.96,-2.65) -- (1.49,-2.65) -- cycle;
\draw[chipgreendk, line width=0.5pt]
  (1.55,-2.0) -- (1.90,-2.0) -- (1.96,-2.65) -- (1.49,-2.65) -- cycle;
\node[font=\tiny\sffamily, text=chipgreendk] at (1.73,-2.35) {chips};

\fill[eggcream]  (3.05,-2.85) ellipse (0.35 and 0.22);
\fill[white]     (3.05,-2.75) ellipse (0.20 and 0.14);
\draw[eggborder, line width=0.5pt] (3.05,-2.85) ellipse (0.35 and 0.22);
\node[font=\tiny\sffamily, text=eggborder] at (3.05,-3.12) {eggs};

\draw[->, gray!60, line width=0.8pt]
  (4.35,-1.9) -- (5.85,-1.9);

\fill[agentbg, rounded corners=8pt]
  (5.9,-0.15) rectangle (11.1,-5.5);
\draw[agentborder, line width=0.7pt, rounded corners=8pt]
  (5.9,-0.15) rectangle (11.1,-5.5);

\fill[agentbg] (8.5,-3.05) circle (0.09);
\draw[agentborder, line width=0.5pt] (8.5,-3.05) circle (0.09);
\fill[agentbg] (8.5,-2.80) circle (0.12);
\draw[agentborder, line width=0.5pt] (8.5,-2.80) circle (0.12);
\fill[thoughtbg]
  (6.7,-0.55) [rounded corners=14pt] rectangle (10.3,-2.55);
\draw[agentborder, line width=0.7pt]
  (6.7,-0.55) [rounded corners=14pt] rectangle (10.3,-2.55);
\node[font=\small\sffamily\itshape, text=gray!70!black, align=center]
  at (8.5,-1.55) {Which object\\ is next?};

\fill[white, rounded corners=6pt] (7.85,-3.0) rectangle (9.15,-4.2);
\draw[agentborder, line width=0.6pt, rounded corners=6pt] (7.85,-3.0) rectangle (9.15,-4.2);
\fill[robotblue!80] (8.18,-3.45) circle (0.13);
\fill[robotblue!80] (8.82,-3.45) circle (0.13);
\draw[gray!60, line width=0.9pt, line cap=round]
  (8.2,-3.85) .. controls (8.5,-4.05) .. (8.8,-3.85);
\draw[gray!50, line width=0.7pt, line cap=round] (8.5,-3.0) -- (8.5,-2.72);
\fill[robotblue!70] (8.5,-2.68) circle (0.09);

\draw[gray!30, thin] (6.1,-4.35) -- (10.9,-4.35);


\fill[openaiblack!90] (7.2,-4.85) circle (0.42);
\foreach \a in {0,60,120}{
  \fill[white, rotate around={\a:(7.2,-4.85)}]
    (7.2,-4.85) ellipse (0.10 and 0.27);
}
\node[font=\tiny\sffamily, text=gray!70!black] at (7.2,-5.36) {OpenAI};

\begin{scope}[shift={(8.5,-4.85)}]
  \fill[gemblue]
    (0,0) -- (0,-0.42) .. controls (0.08,-0.14) and (0.14,-0.08) .. (0.42,0)
    .. controls (0.14,0.08) and (0.08,0.14) .. (0,0.42)
    .. controls (-0.08,0.14) and (-0.14,0.08) .. (-0.42,0)
    .. controls (-0.14,-0.08) and (-0.08,-0.14) .. (0,-0.42) -- cycle;
  \fill[gemred]   (0,0) -- (0,-0.42) .. controls (0.08,-0.14) and (0.14,-0.08) .. (0.42,0) -- cycle;
  \fill[gemgreen] (0,0) -- (0.42,0) .. controls (0.14,0.08) and (0.08,0.14) .. (0,0.42) -- cycle;
  \fill[gemyellow](0,0) -- (0,0.42) .. controls (-0.08,0.14) and (-0.14,0.08) .. (-0.42,0) -- cycle;
\end{scope}
\node[font=\tiny\sffamily, text=gray!70!black] at (8.5,-5.36) {Gemini};

\fill[claudecoral!90] (9.8,-4.85) circle (0.42);
\draw[white, line width=0.8pt, line cap=round]
  (9.65,-5.05) -- (9.80,-4.60);
\draw[white, line width=0.8pt, line cap=round]
  (9.95,-5.05) -- (9.80,-4.60);
\draw[white, line width=0.7pt, line cap=round]
  (9.71,-4.88) -- (9.89,-4.88);
\node[font=\tiny\sffamily, text=gray!70!black] at (9.8,-5.36) {Claude};

\draw[->, gray!60, line width=0.8pt]
  (11.25,-1.9) -- (12.35,-1.9);


\fill[seqbg, rounded corners=4pt] (12.4,-0.4) rectangle (14.0,-2.4);
\draw[agentborder, line width=0.6pt, rounded corners=4pt] (12.4,-0.4) rectangle (14.0,-2.4);
\fill[canamberdk] (13.2,-0.85) ellipse (0.38 and 0.13);
\fill[canamberlt] (12.82,-0.85) rectangle (13.58,-1.55);
\fill[canamberdk] (13.2,-1.55) ellipse (0.38 and 0.13);
\fill[canamberdk!60] (12.82,-0.85) rectangle (13.58,-0.98);
\draw[canamberdk, line width=0.5pt] (12.82,-0.85) rectangle (13.58,-1.55);
\draw[canamberdk, line width=0.5pt] (13.2,-0.85) ellipse (0.38 and 0.13);
\draw[canamberdk, line width=0.5pt] (13.2,-1.55) ellipse (0.38 and 0.13);
\node[font=\tiny\sffamily, text=canamberdk!80!black] at (13.2,-1.22) {can};
\node[font=\tiny\sffamily, text=gray!70!black] at (13.2,-2.20) {1st};
\draw[->, gray!50, line width=0.7pt] (14.05,-1.4) -- (14.45,-1.4);

\fill[seqbg, rounded corners=4pt] (14.5,-0.4) rectangle (16.0,-2.4);
\draw[agentborder, line width=0.6pt, rounded corners=4pt] (14.5,-0.4) rectangle (16.0,-2.4);
\fill[applered]   (15.25,-1.25) ellipse (0.40 and 0.36);
\fill[applereddm] (15.25,-1.08) ellipse (0.27 and 0.20);
\draw[applereddk, line width=0.5pt] (15.25,-1.25) ellipse (0.40 and 0.36);
\draw[brown!60!black, line width=0.7pt, line cap=round]
  (15.25,-0.89) .. controls (15.28,-0.76) .. (15.31,-0.68);
\fill[leafgreen, rotate around={-20:(15.42,-0.67)}]
  (15.42,-0.67) ellipse (0.12 and 0.07);
\draw[leafgreendk, line width=0.3pt, rotate around={-20:(15.42,-0.67)}]
  (15.42,-0.67) ellipse (0.12 and 0.07);
\node[font=\tiny\sffamily, text=applereddkk] at (15.25,-1.72) {apple};
\node[font=\tiny\sffamily, text=gray!70!black] at (15.25,-2.20) {2nd};
\draw[->, gray!50, line width=0.7pt] (16.05,-1.4) -- (16.45,-1.4);

\fill[seqbg, rounded corners=4pt] (16.5,-0.4) rectangle (17.8,-2.4);
\draw[agentborder, line width=0.6pt, rounded corners=4pt] (16.5,-0.4) rectangle (17.8,-2.4);
\fill[breadlt, rounded corners=4pt] (16.72,-1.05) rectangle (17.58,-1.60);
\fill[breadwarm] (17.15,-1.05) ellipse (0.35 and 0.13);
\draw[canamberdk, line width=0.5pt, rounded corners=4pt] (16.72,-1.05) rectangle (17.58,-1.60);
\node[font=\tiny\sffamily, text=canamberdk!80!black] at (17.15,-1.80) {bread};
\node[font=\tiny\sffamily, text=gray!70!black] at (17.15,-2.20) {3rd};
\node[font=\small\sffamily, text=gray!50] at (18.0,-1.4) {\ldots};

\node[font=\tiny\sffamily\itshape, text=gray!60] at (14.8,-2.65) {$\downarrow$ last item};

\fill[seqbg, rounded corners=4pt] (13.6,-3.05) rectangle (15.95,-4.75);
\draw[agentborder, line width=0.6pt, rounded corners=4pt] (13.6,-3.05) rectangle (15.95,-4.75);
\fill[eggcream] (14.78,-3.65) ellipse (0.44 and 0.28);
\fill[white]    (14.78,-3.48) ellipse (0.24 and 0.16);
\draw[eggborder, line width=0.5pt] (14.78,-3.65) ellipse (0.44 and 0.28);
\node[font=\tiny\sffamily, text=eggborder] at (14.78,-4.08) {eggs};
\node[font=\tiny\sffamily, text=gray!70!black] at (14.78,-4.55) {last};

\end{tikzpicture}
}
\caption{An AI model (OpenAI, Gemini, or Claude) receives a top-down scene of grocery objects and a box, reasons about packing order, and outputs an ordered packing sequence from first to last. Can it pack like humans?}
\label{fig:packing}
\vspace{-1.5em}
\end{figure}
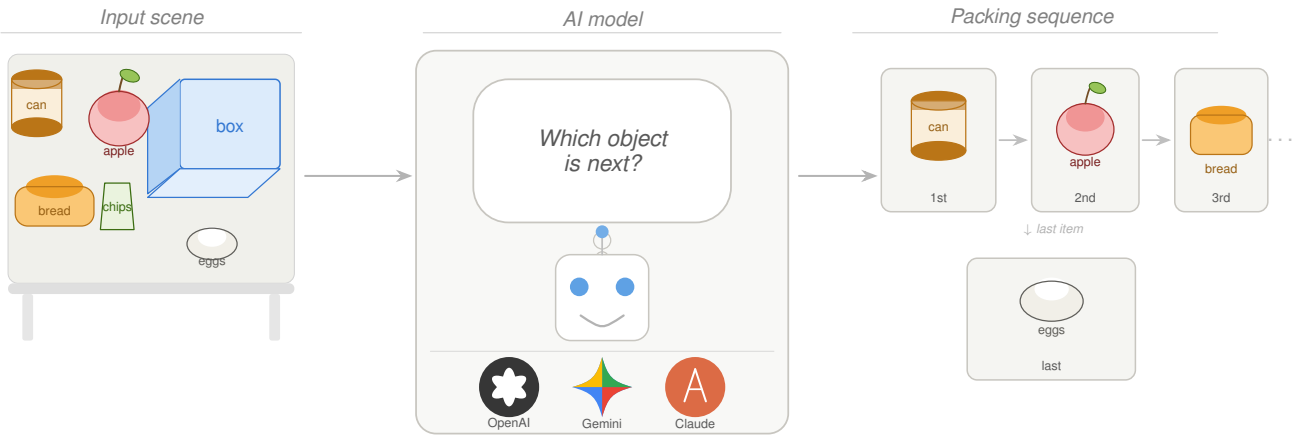


As such, we conduct a structured evaluation of sixteen model variants across three providers: OpenAI GPT, Google Gemini, and Anthropic Claude; assessing their ability to produce human-aligned sequential packing orders for grocery items (diagram is shown in Fig. \ref{fig:packing}). The human baseline demonstrations are available in the dataset from Santos et al. \cite{santos2024learning}. We benchmark the models under three prompt paradigms: (1) \textbf{text-only}, only a randomized list of object names is supplied; (2) \textbf{image-only}, only a top-down screenshot of the scene (containing the objects and a box) is provided; and (3) \textbf{text+image}, the combining modalities. 

First, we compute Kendall's $\tau$ rank correlation between model-generated sequences and both the prompted initial random sequences and the human ground-truth sequences. Second, we analyse first- and last-item selection tendencies, reporting the empirical probability that each object is placed first or last in the sequence. Third, we evaluate first-$k$ overlap ($k \in \{1, 3, 5\}$) between model and human sequences, providing a localised measure of alignment focused on the earliest packing decisions, which are the most consequential for the structural integrity of the final packed box. Fourth, we report raw positional error (mean absolute error in sequence position) to quantify, in absolute terms, how far each model places individual objects from their modal human-assigned location. Beyond sequencing accuracy, we characterize two additional dimensions of practical relevance: object hallucination rates and model compliance.

The paper is organized as follows: Section~\ref{sec:related} reviews related work. Section~\ref{sec:methodology} describes the experimental setup, the different modalities and models, and the prompting conditions. Section~\ref{sec:experiments} is reserved for discussion of results. Section~\ref{sec:conclusion} is the overall conclusion and future work.

%% file: 2_related_work.tex
\section{Related Work}
\label{sec:related}

\textbf{LLMs as Task Planners:} 
LLMs are increasingly utilized as zero-shot planners to extract actionable knowledge for robotic systems in real-world environments \cite{bian2025}. SayCan~\cite{ahn2022can} demonstrated that LLMs can be combined with affordance functions to ground language instructions in physically feasible actions. Inner Monologue~\cite{huang2022inner} enhance these capabilities by incorporating closed-loop linguistic feedback, including success detection and scene descriptions. Another approaches such as Code as Policies~\cite{liang2023code} and ProgPrompt~\cite{singh2023progprompt} use LLMs to generate robot programs directly, while recent reviews establish modality-centric taxonomies for planning in service robotics \cite{xu2026}.
These works, however, focus primarily on task completion rather than on the human-likeness or -preference.

\textbf{VLMs for Physical Reasoning:} 
VLMs such as GPT\cite{openai_gpt54_2026}, Gemini~\cite{google_gemini3_2026}, and Claude~\cite{anthropic_claude46_sonnet_2026} have shown promising results on visual question answering and scene understanding benchmarks. Works such as SpatialVLM~\cite{chen2024spatialvlm} begin to address spatial reasoning, while EmbodiedGPT~\cite{mu2024embodiedgpt} integrates VLMs into embodied planning pipelines. The DeepPHY \cite{xu2026} benchmark was introduced to systematically evaluate how agentic VLMs understand fundamental physical principles, revealing that even state-of-the-art models struggle to translate descriptive knowledge into precise, predictive control. Gao et al. \cite{gao2023} demonstrate that fine-tuning on object-centric datasets significantly enhances a model's grasp of concepts such as fragility and material composition. However, evaluations against fine-grained human behavioral data are still underexplored. 

\textbf{Object Packing and Sequencing:}
Object sequencing serves as a critical testbed for AI because it requires reasoning grounded in human heuristics, such as placing heavy items before fragile ones. A key recent contribution is LLM-pack\cite{blei2025llm}, which investigates intuitive grocery handling specifically for logistics applications. More recent work in manipulation and household robotics addresses object rearrangement~\cite{batra2020rearrangement, shridhar2020alfred}, but does not focus on the sequence of objects as a preference.

%% file: 3_methodology.tex
\section{Methodology}
\label{sec:methodology}

\subsection{Human Baseline: Box packing with Everyday items}

\begin{figure}[h]
  \centering
    \includegraphics[width=0.95\linewidth]{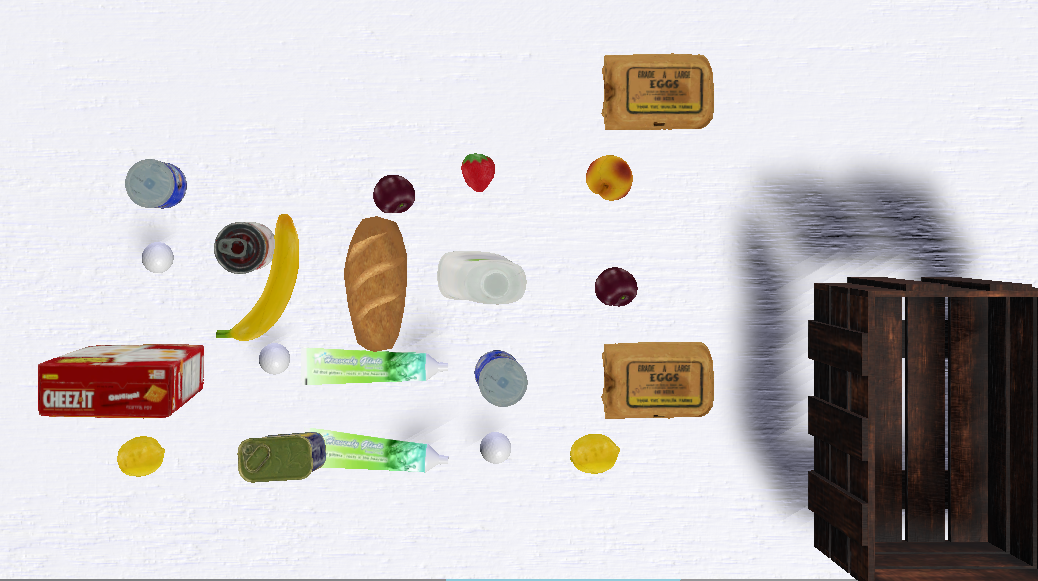}
  \caption{An example of a top-down view image provided to the VLMs as an image prompt. Found in the github repository of BoxED (participant n. 31, 4th sequence - $p31\_s4$).}
  \label{fig:top_down}
  \vspace{-1em}
\end{figure}

The human packing sequences are publicly available in \cite{santos2024learning}, a box packaging environment BoxED\footnote{\href{https://github.com/andrejfsantos4/BoxED}{BoxED dataset}} built in virtual reality (VR). It contains a dataset with 43 participants covering 263 packing scenes and 24 distinct grocery-like objects. In this work we use two data streams from the BoxED dataset: (i) the \textbf{Human Sequences} of packing, which are the human baseline against which all AI models are compared; and (ii) the top-down image of all packing scenes, which is a screenshot of the table-top with the objects and the box. An example of a top-down image taken from the dataset is shown in Fig. \ref{fig:top_down}. 

Analysis of the dataset shows that each trial contains a unique object list and configuration. In the total dataset the sequences have an average of 17.4 (max: 25, min: 6) objects with object duplication varying from 0 to 5.

\subsection{Models Evaluated}

We evaluate models from three leading AI providers, selecting the most advanced and/or recent variants available at the time of evaluation:

\begin{itemize}
    \item \textbf{OpenAI GPT}: We evaluate GPT-5.6 models (Sol, Terra, and Luna variants) which present, at the time, the flagship versions. In addition we include the results for GPT-5.5, GPT-5.4, GPT-5.4-mini and GPT-5.1, covering the previous flagship, lightweight, and one of the most popular variants of OpenAI's VLM models.
    \item \textbf{Google Gemini}: We picked Gemini 3 and Gemini 2.5 Flash, representing the high-capability Google's models. In addition we test Gemini Robotics ER 1.5 Preview, their state-of-the-art ``embodied reasoning (ER) model specialized in understanding physical spaces, planning, and making logical decisions''. 
    \item \textbf{Anthropic Claude}: We evaluate Claude Sonnet 5, Opus 4.8, and Claude Haiku 4.5, representing the flagships and lightweight variants of Anthropic's. We also include results for Sonnet 4.6, Opus 4.6 and the brand new Fable 5, which is their most capable model. 
\end{itemize}

We deliberately selected frontier, closed-weight models (GPT, Gemini, and Claude families) because our primary interest is in the \emph{upper bound} of implicit physical reasoning achievable by current LLMs and VLMs, without any task-specific fine-tuning or retrieval augmentation. These models represent the benchmark against which future open-weight alternatives will be measured. All models were queried against fixed, dated API endpoints, and exact version strings are reported throughout so that our results can be revisited as model versions evolve. We acknowledge that closed-weight models do not offer the same reproducibility guarantees as open-weight alternatives (e.g., Llama~\cite{touvron2023llamaopenefficientfoundation}), and we discuss the implications of this limitation in Section~\ref{sec:discussion}. 
All models were accessed via their respective official APIs with no fine-tuning or retrieval augmentation applied. 

\subsection{Prompt Modalities}
\label{sec:prompt}

We design three distinct prompting conditions to evaluate model behaviour across different input types:

\subsubsection{Text-Only Prompt (T)}

In the text-only condition, the model receives a randomized list of grocery item names and is asked to produce an ordered packing sequence. The randomization is performed on a per human sequence basis, i.e. for each human sequence data sample the list of objects was randomized before sending as a prompt. The prompt template used is a follows:

\vspace{4pt}
\noindent\fbox{%
    \parbox{0.95\columnwidth}{%
    \small
    \textbf{System:} "You are an intelligent AI, assisting a robot in packing a bag of groceries. 
    
    Here is a list of objects that will be in a table in front of you. You have to pack these objects in a particular order (which you think is the best) for packing groceries. 
    
    Output your answer with exactly one row in the format: 'object1, object2...'. Order the objects from the first to enter the box to the last. 
    Do not add any other text, just the ordered list of objects in the specified format for the task."\\[4pt]
    \textbf{User:} List of objects: \texttt{[\textit{random list of objects}]}}
    }
    
\vspace{4pt}

\subsubsection{Image-Only Prompt (I)}

In the image-only condition, a top-down screenshot of the grocery items distributed on a flat surface, with an empty box visible alongside them, is provided to the VLMs. In this condition no object names are given. The prompt template is:

\vspace{4pt}
\noindent\fbox{%
    \parbox{0.95\columnwidth}{%
    \small
    \textbf{System:} "You are an intelligent AI, assisting a robot in packing a bag of groceries. 
    
    You are provided with an image of a table with objects and a wooden crate (this wooden crate is the box). You have to pack these objects in a particular order (which you think is the best) for packing groceries. 
    
    Output your answer with exactly one row in the format: 'object1, object2...'. Order the objects from the first to enter the box to the last. 
    Do not add any other text, just the ordered list of objects in the specified format for the task."\\[4pt]
    \textbf{User:} \texttt{[top-down image]}
    }%
}
\vspace{4pt}

\subsubsection{Text + Image Prompt (T+I)}

In the combined condition, both the top-down image and the random list of objects are provided. This condition is designed to assess whether visual grounding improves or disrupts the model's reasoning relative to text alone, and whether the explicit list reduces hallucination relative to the image-only condition.

\vspace{4pt}
\noindent\fbox{%
    \parbox{0.95\columnwidth}{%
    \small
    \textbf{System:} "You are an intelligent AI, assisting a robot in packing a bag of groceries.  
    
    Here is a list of objects that will be in a table in front of you. You are also provided with an image of a table with objects and a wooden crate (this wooden crate is the box). The goal is for you to pack all the objects inside the wooden crate. You have to pack these objects in a particular order (which you think is the best) for packing groceries. 
    
    Output your answer with exactly one row in the format: 'object1, object2...'. Order the objects from the first to enter the box to the last. 
    Do not add any other text, just the ordered list of objects in the specified format for the task."\\[4pt]
    \textbf{User:} \texttt{[top-down image]}\\
    List of objects: \texttt{[\textit{random list of objects}]}
    }%
}
\vspace{4pt}

\subsection{Evaluation Metrics}

We evaluate model outputs along four metrics:

\textbf{(1) Sequence Alignment.} We compute the Kendall's $\tau$ rank correlation of each model's output sequence against the human sequences from the dataset. Higher $\tau$ indicates closer alignment with human packing preferences. We also compare against the initial random sequence to check if the model is just imitating the input.

\textbf{(2) First- and Last-Item Preference.} We report, for the best performing models, the frequency with which a certain item is chosen to be packed first and last on the box. This reveals systematic biases in model reasoning about item priority and discrepancies towards human decision making.

\textbf{(3) First-k overlap.} In the T and T+I conditions, we compute the overlap of the first-k objects to the human sequences.

\textbf{(4) Object Hallucination Rate.} In the image-only condition, we compute the proportion of model responses that include at least one object not visible in the provided image. We additionally report the mean number of hallucinated objects per response.

\textbf{(5) Model Compliance.} We annotate model responses for format compliance failures, including: (a) inclusion of the box as a packing item, (b) addition of unsolicited explanations or caveats, and (c) refusal or partial response.

%% file: 4_experiments.tex
\section{Experiments}
\label{sec:experiments}

\subsection{Overview}

We request that each model provide an answer to all 263 \textbf{Human Sequences}. In order to have a fair assessment of each model's capability the input provided to all models is the sequence of objects randomized. The same randomized list of object per experiment (\textbf{Initial Sequences}) are provided to all models for comparable results. All model's output are a single line with the objects in a sequence; in situations where a model produced non-compliant outputs, a standardised correction procedure was applied (detailed in Section~\ref{sec:compliance}). For the I and T+I prompts the top-down images (1280×720 px, PNG, RGBA) are encoded as Base64 strings and passed directly to each model's API as inline image data. This approach ensures reproducibility of image bytes at experiment time regardless of network state. 

\subsection{Sequence Alignment with Human Preferences}

Table~\ref{tab:kendall} reports the mean Kendall's $\tau$ rank correlation between each model's output sequences for both the initial prompt and the human ground-truth sequences from BoxED, across the two prompt conditions. Condition I is not included due to lack of object name consistency and hallucinations. 

\begin{table}[h]
\centering
\caption{Mean $\pm$ std Kendall's $\tau$ rank correlation per model and prompt
         (T\,=\,text-only, T+I\,=\,text+image). Best in \textbf{Bold}.}
\label{tab:kendall}
\setlength{\tabcolsep}{2pt}
\scriptsize
\begin{tabular}{l
    S[table-format=-1.2(4), separate-uncertainty, table-align-uncertainty]
    S[table-format=-1.2(4), separate-uncertainty, table-align-uncertainty]
    @{\hskip 4pt}
    S[table-format=-1.2(4), separate-uncertainty, table-align-uncertainty]
    S[table-format=-1.2(4), separate-uncertainty, table-align-uncertainty]}
\toprule
& \multicolumn{2}{c}{\textbf{vs.\ Initial Sequences}}
  & \multicolumn{2}{c}{\textbf{vs.\ Human Sequences}} \\
\cmidrule(lr){2-3} \cmidrule(lr){4-5}
\textbf{Model} & \textbf{T} & \textbf{T+I}
                                   & \textbf{T} & \textbf{T+I} \\
\midrule
  GPT-5.6-sol & 0.01 +- 0.23 & 0.00 +- 0.22 & 0.44 +- 0.23 & 0.47 +- 0.22 \\
  GPT-5.6-terra & 0.03 +- 0.22 & 0.04 +- 0.23 & 0.42 +- 0.23 & 0.47 +- 0.23 \\
  GPT-5.6-luna & 0.02 +- 0.22 & 0.03 +- 0.23 & 0.33 +- 0.24 & 0.49 +- 0.21 \\
  GPT-5.5 & 0.03 +- 0.22 & 0.02 +- 0.23 & 0.44 +- 0.22 & 0.50 +- 0.21 \\
  GPT-5.4      & 0.03 +- 0.23 & 0.01 +- 0.23 & 0.48 +- 0.25 & \bfseries 0.52 +- 0.21 \\
  GPT-5.4-mini & 0.03 +- 0.24 & 0.15 +- 0.33 & 0.48 +- 0.23 & -0.02 +- 0.37 \\
  GPT-5.1      & 0.02 +- 0.22 & 0.44 +- 0.49 & \bfseries 0.49 +- 0.20 & 0.04 +- 0.34 \\
\midrule
Gemini 3 Flash & 0.01 +- 0.23 & 0.01 +- 0.21 & \bfseries 0.49 +- 0.23 & \bfseries 0.55 +- 0.19 \\
Gemini 2.5 Flash & -0.00 +- 0.21 & 0.03 +- 0.23 & 0.45 +- 0.21 & 0.51 +- 0.19 \\
Gemini Robotics 1.5 & -0.01 +- 0.22 & 0.06 +- 0.21 & 0.42 +- 0.19 & 0.50 +- 0.19 \\

\midrule
Claude Fable 5      & 0.02 +- 0.22 & 0.03 +- 0.22 & 0.49 +- 0.20 & \bfseries 0.54 +- 0.20 \\
Claude Haiku 4.5    & 0.01 +- 0.23 & 0.17 +- 0.40 & 0.41 +- 0.24 & 0.05 +- 0.36 \\
Claude Opus 4.6     & 0.01 +- 0.22 & 0.00 +- 0.23 & 0.56 +- 0.20 & 0.45 +- 0.22 \\
Claude Opus 4.8     & 0.05 +- 0.22 & 0.05 +- 0.21 & \bfseries 0.57 +- 0.20 & 0.52 +- 0.20 \\
Claude Sonnet 4.6   & -0.00 +- 0.22 & 0.02 +- 0.26 & 0.45 +- 0.20 & 0.35 +- 0.30 \\
Claude Sonnet 5     & 0.06 +- 0.22 & 0.08 +- 0.25 & 0.51 +- 0.19 & 0.38 +- 0.28 \\
\bottomrule
\end{tabular}
\end{table}

\begin{figure*}[h]
    \centering
    \includegraphics[width=\linewidth]{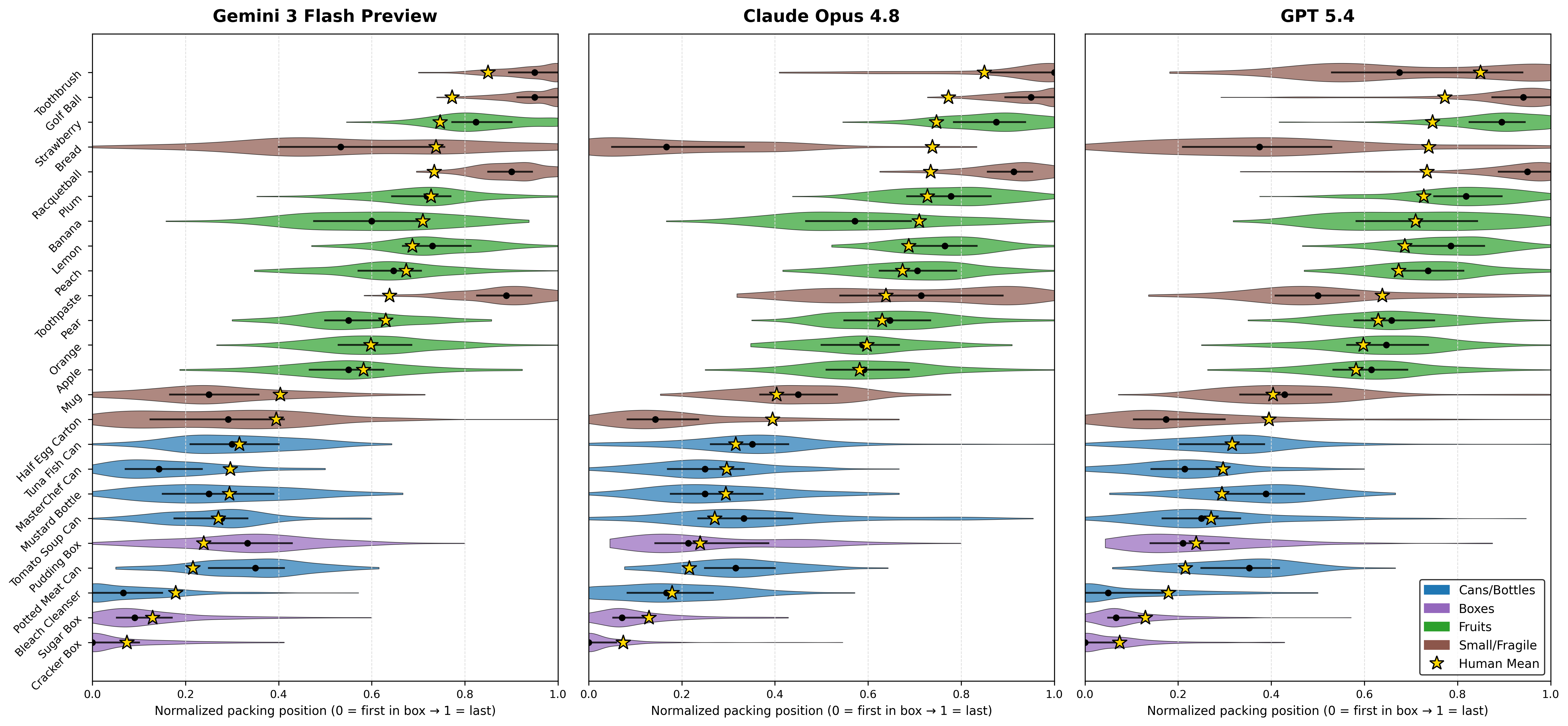}
    \caption{The normalized object sequence position. The dot is the median and objects' order is according to human average ordering (star symbol).}
    \label{fig:combined}
\end{figure*}

\textbf{Text-only condition.}
Claude Opus~4.8 achieves the highest alignment with human sequences under the text-only (T) prompt ($\tau = 0.57$), followed closely by Opus 4.6. This result is a bit surprising given the new release of Fable 5, the most capable model released by Anthropic. Opus~4.8 and Opus~4.6 are still one of the largest and most capable models outperforming the other smaller variants. In this test, the models are without any visual grounding, hence they must rely exclusively on parametric knowledge about object properties (weight, fragility, size, etc). The largest models of OpenAI and Gemini, although similarly scaled, perform better in the combined condition (T+I), suggesting that visual information is more complementary for those architectures.

\textbf{Text+image condition.}
In the T+I condition Gemini 3 Flash leads ($\tau = 0.54$) closely followed by GPT-5.4 ($\tau = 0.52$), and Opus~4.8 ($\tau = 0.52$). 
The largest models of OpenAI and Gemini although equally as big perform better in the combined condition (T+I), suggesting that visual information is more complementary for those architectures. Claude Opus~4.8, despite its strong (T) performance, generates less correlated results with human baseline ($\tau = 0.52$) in a multi-modal setting. It may suggests that adding visual information does not uniformly improve reasoning about physical ordering, and may even introduce conflicting signals for models that are strong text-only reasoners. Their most advanced model Claude Fable 5 improved the results in the T+I condition, breaking the pattern observed in the previous models where multi-modality (T+I) results in less alignment with human preference when compared to single-modality (T). Gemini Robotics 1.5 ER Preview, despite its ``embodied reasoning'' it did not outperform its general-purpose counterparts, indicating that end-to-end embodied training does not straightforwardly transfer to implicit packing strategy. 

\textbf{Reasoning vs.\ randomness.}
An important sanity check is the left half of Table~\ref{tab:kendall}, which reports $\tau$ against the initial prompt sequence (randomized sequences). Most models score near zero against the random sequences, meaning their sequences reflect some sort of reasoning about object ordering. However, models that show no correlation with human performance (Haiku 4.5, GPT 5.4 mini and GPT 5.1) they show a high correlation with the initial prompt, suggesting a qualitative failure mode: adding an image can actively disrupt the reasoning process in smaller or less capable models. This points to a discrepancy, visual input helps capable models and hurts weaker ones, which has an implication for deployment scenarios where model size is an issue. 

\textbf{Comparing per-object in sequence vs human-baseline}
Fig. \ref{fig:combined} shows the position-normalised distributions of each object's sequence location for each of the provider's best models. Objects are separated into categories for better illustration (cans/bottles in blue, boxes in purple, fruits in green, and small/fragile in brown). Across models, certain objects consistently occupy predictable locations: fruits tend to get grouped and placed at the end, can/bottles and boxes are placed in the beginning which is in broad agreement with human behaviour. However, the most problematic cases, the fragile objects (e.g. half egg carton, bread, and mug) either present more diffuse distributions indicative of lower positional confidence, or in the case of Opus 4.8 they are packed fairly early in the sequence, which goes against human common-sense. Given their risk of getting squished or cracking, bread and eggs are usually placed fairly late by humans. Crucially, this failure is not a property of any single model family, it appears across providers, suggesting it reflects a systematic limitation in how LLMs and VLMs represent physical consequence rather than a provider-specific gap. This is for us the most glaring mistake that AI models still make that goes against human logic.

\subsection{First- and Last-Item Selection Tendencies}

\begin{figure}[htp]
    \centering
    \includegraphics[width=\linewidth]{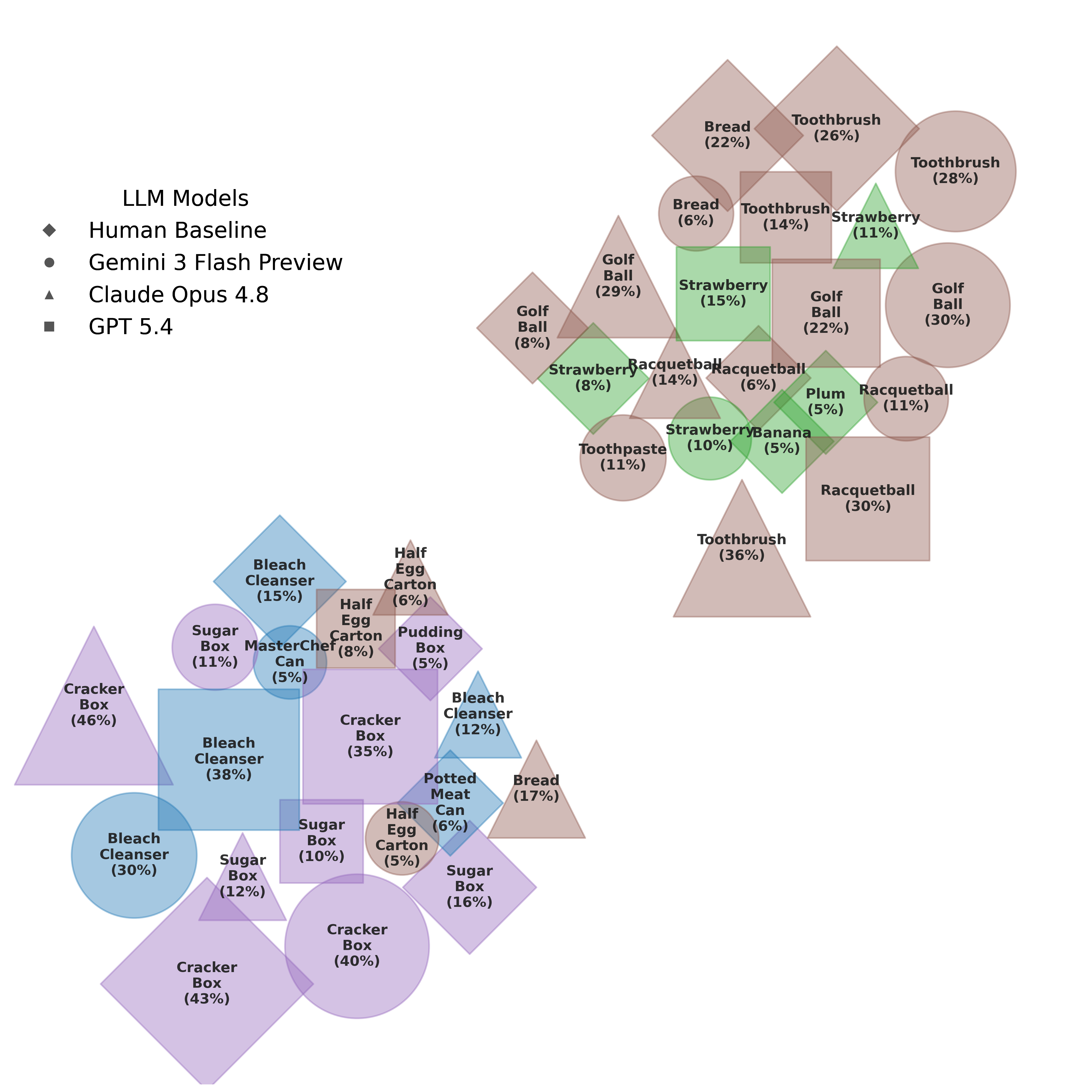}
    \caption{Likelihood of item picked first (bottom-left) or last (top-right).}
    \label{fig:bubbles}
\end{figure}

To emphasize the object selection for the first and last placed, Fig. \ref{fig:bubbles} shows the probability of each object being selected first or last, for each model. Across all models, the set of items most frequently placed last aligns reasonably well with human behaviour (Humans choose toothbrush 26\%, bread 22\%, strawberry 8\%, golf ball 6\%). This result suggests that the best models have understood that small/fragile objects usually going in last. 

The more critical discrepancy arises for the very first object. Certain models, notably GPT-5.4 and Claude Opus 4.8, show a fairly high probability of placing fragile objects (bread and half-carton eggs) first in the box. This behaviour is almost never observed in human demonstrations, where the first-placed item is reliably heavy and rigid (Humans choose Cracker Box 43\%, Sugar Box 16\%, Bleach Cleanser 15\%, Potted Meat Can 6\%). Placing a fragile item at the bottom of the box is physically problematic: risking crushing or breakage. This failure illustrates a fundamental limitation of using LLMs/VLMs for physical task planning without explicit constraint enforcement or human oversight. This failure mode is particularly instructive because it occurs in models that otherwise achieve strong global alignment with human sequences. It illustrates that aggregate rank-correlation metrics can mask locally catastrophic decisions, a finding that motivates the need for boundary-sensitive evaluation metrics beyond global $\tau$. It also suggests that models possess general knowledge of packing heuristics without internalising the physical consequence of violating them in specific positions. Additional instructions can partially mitigate this but anticipating every such edge case in advance is extremely cumbersome and difficult, and models that require constraint specification offer limited benefit over rule-based planners.

\subsection{First-$k$ overlap with human sequences} 

Table~\ref{tab:model_performance_grouped} quantifies the overlap between each model's first $k$ selected items and the human baseline. The ranking of models shows surprising results compared with Table~\ref{tab:kendall}: Claude Opus 4.8 leads in the T condition for first-1 but is surpassed by the previous release 4.6 in the following first-k (k=3,5) and Fable 5 showing less agreement with human preference compared to both. In the T+I, Gemini 3 seems to present consistent results with Table~\ref{tab:kendall} although at first-5 it gets surpassed by several other models, where surprisingly GPT-5.5 is the most agreeable. In the OpenAI family it is recurring trend that the previous versions GPT-5.5 and GPT-5.4 achieve higher human-likeness against the newer GPT-5.6 variants. Importantly, the same models that exhibit catastrophic degradation under T+I in Table~\ref{tab:kendall} (GPT-5.4~mini, GPT-5.1, Haiku~4.5) also score poorly on First-$k$ in the T+I condition, confirming that their failures are not distributed across the sequence but are concentrated in the early selections.

\begin{table}[h]
\caption{Model Human-likeness to First-k objects in sequences}
\centering
\begin{tabular}{llccc}
\hline
\textbf{Provider} & \textbf{Model} & \textbf{First-1} & \textbf{First-3} & \textbf{First-5} \\
\hline

\multicolumn{5}{c}{\textbf{Text-only Prompt}} \\
\hline

\multirow{3}{*}{OpenAI}
  & GPT-5.6 Sol    & 0.1863 & 0.4144 & 0.6517 \\
  & GPT-5.6 Terra  & 0.1901 & 0.3942 & 0.6304 \\
  & GPT-5.6 Luna   & 0.1255 & 0.3612 & 0.6129 \\
  & GPT-5.5        & 0.2015 & 0.4373 & 0.6433 \\
  & GPT-5.4        & 0.2015 & 0.4373 & 0.6433 \\
  & GPT-5.4 mini   & 0.2281 & 0.4816 & 0.6464 \\
  & GPT-5.1        & 0.2129 & 0.4322 & 0.6570 \\
\midrule

\multirow{3}{*}{Google}
  & Gemini 3 Flash Preview        & 0.2205  & 0.4512    & 0.6548    \\
  & Gemini 2.5 Flash              & 0.2015 & 0.3891 & 0.6167 \\
  & Gemini Robotics 1.5 & 0.1483 & 0.3739 & 0.6403 \\
\midrule

\multirow{3}{*}{Anthropic}
  & Fable 5  & 0.1559 & 0.3802 & 0.6563 \\
  & Opus 4.8   & \textbf{0.4525} & 0.5741 & 0.6882 \\
  & Opus 4.6   & 0.4259 & \textbf{0.6058} & \textbf{0.7072} \\
  & Sonnet 5 & 0.2776 & 0.4930 & 0.6867 \\
  & Sonnet 4.6 & 0.2662 & 0.4398 & 0.6494 \\
  & Haiku 4.5  & 0.2205 & 0.4284 & 0.5856 \\

\hline
\multicolumn{5}{c}{\textbf{Text+Image Prompt}} \\
\hline

\multirow{3}{*}{OpenAI}
  & GPT-5.6 Sol    & 0.2624 & 0.4740 & 0.6776 \\
  & GPT-5.6 Terra  & 0.3536 & 0.5336 & 0.6852 \\
  & GPT-5.6 Luna   & 0.2433 & 0.4778 & 0.6608 \\
  & GPT-5.5        & 0.3764 & 0.5551 & \textbf{0.7148} \\
  & GPT-5.4        & 0.4449 & 0.5701 & 0.6669 \\
  & GPT-5.4 mini   & 0.1103 & 0.2003 & 0.2913 \\
  & GPT-5.1        & 0.1293 & 0.2079 & 0.3460 \\
\midrule

\multirow{3}{*}{Google}
  & Gemini 3 Flash        & \textbf{0.4791}    & \textbf{0.5741} & 0.6639    \\
  & Gemini 2.5 Flash              & 0.1977 & 0.4132 & 0.6631 \\
  & Gemini Robotics 1.5 & 0.1635 & 0.3701 & 0.6525 \\
\midrule

\multirow{3}{*}{Anthropic}
  & Fable 5    & 0.3612 & 0.5272 & 0.6852 \\
  & Opus 4.8   & 0.4601 & 0.5285 & 0.6487 \\
  & Opus 4.6   & 0.3384 & 0.4271 & 0.5848 \\
  & Sonnet 5   & 0.3308 & 0.4461 & 0.5521 \\
  & Sonnet 4.6 & 0.3422 & 0.4157 & 0.5490 \\
  & Haiku 4.5  & 0.0989 & 0.2066 & 0.3490 \\

\hline
\end{tabular}
\label{tab:model_performance_grouped}
\vspace{-2em}
\end{table}

\subsection{Object Position Error}

Table~\ref{tab:position_error} complements the rank-correlation analysis with a raw position error metric, i.e. mean absolute error (MAE) that measures how far, in absolute sequence position, each model places an object from its modal human-baseline position. The best-performing models, GPT-5.4 ($3.16 \pm 1.39$), Gemini 3 Flash ($2.95 \pm 1.25$), and Claude Opus 4.8 ($2.87 \pm 1.32$), achieve errors of approximately three positions, meaning that on average each object is placed within three slots of where humans typically place it. Contrasting these with one of the worst-performing, GPT-5.1 under T+I ($5.57 \pm 1.93$), reveals a near-50\% reduction in positional error between the worst and best cases. In practical terms, an error of approximately three positions in a sequence of 17 items implies that while the model does not recover the exact human packing order, the relative structure of the sequence is broadly preserved: heavy items appear early, fragile items appear late, although as we saw, though with some egregious mistakes. The consistency of the $\sim$3-position error ceiling across multiple model families and providers suggests this may reflect an intrinsic difficulty of the task rather than a provider-specific limitation.

\begin{table}[h]
\caption{Position error. Best models (green), worst (red).}
\centering
\begin{tabular}{llcc}
\hline
\textbf{Provider} & \textbf{Model} & \textbf{Raw Pos Error (MAE $\pm$ Std)} \\
\hline

\rowcolor{green!10}
OpenAI
  & GPT-5.6 Sol       & 3.47 $\pm$ 1.32 \\
\rowcolor{green!10}
OpenAI
  & GPT-5.5       & 3.52 $\pm$ 1.32 \\
\rowcolor{green!10}
OpenAI
  & GPT-5.4       & 3.16 $\pm$ 1.39 \\
\rowcolor{green!10}
Google
  & Gemini Robotics & 3.20 $\pm$ 1.21  \\
\rowcolor{green!10}
Google  & Gemini 3 Flash & 2.95 $\pm$ 1.25  \\
\rowcolor{green!10}
Anthropic
  & Fable 5       & 3.32 $\pm$ 1.29  \\
\rowcolor{green!10}
Anthropic
  & Opus 4.8       & 2.87 $\pm$ 1.32  \\
\rowcolor{green!10}
Anthropic
  & Opus 4.6       & 2.93 $\pm$ 1.26  \\
\midrule

\rowcolor{red!10}
OpenAI
  & GPT-5.1        & 5.57 $\pm$ 1.93  \\

\hline
\end{tabular}
\label{tab:position_error}
\vspace{-2em}
\end{table}

\subsection{Object Hallucination in the Image-Only Condition}
\label{sec:hallucination}


It was much more difficult to benchmark the I condition because models having no information on the quantity and names of objects present. Which leads to misclassifications commonly known as hallucinations.  
Table~\ref{tab:hallucination} reports hallucination rates in the image-only condition, defined as the proportion of model responses that include at least one object not visible in the provided screenshot or just a misidentification of an object. To note that there were plenty of synonyms and residual mistakes to the names of the 24 distinct objects (e.g., ``tin'' instead of ``can'', ``yellow bottle'' for ``Mustard Bottle'', or just stating ``box'') and are not considered wrong/hallucinated.

\begin{table}[h]
    \centering
    \caption{Object hallucination in the Image condition.}
    \label{tab:hallucination}
    \begin{tabular}{llcc}
        \toprule
        \multirow{2}{*}{\textbf{Provider}} & \multirow{2}{*}{\textbf{Model}} & \textbf{Sequences w} & \textbf{Total \% of } \\
        & &  \textbf{Halluc. (\%)} & \textbf{Halluc. Items} \\
        \midrule
        \multirow{3}{*}{OpenAI} & GPT-5.5 & 94 & 19 \\
                                & GPT-5.4 & 98 & 26  \\
                                 & GPT-5.1  & 98 & 40  \\
        \midrule
        \multirow{1}{*}{Google} & Gemini Robotics 1.5 & \textbf{84} & \textbf{14} \\
        \midrule
        \multirow{2}{*}{Anthropic} & Opus 4.6 & 96 & 29  \\
        & Opus 4.8 & 86 & 14  \\
        \bottomrule
    \end{tabular}
\vspace{-1em}
\end{table}

The condition I is not present in Table \ref{tab:kendall} as the results are fairly hard to compare against human sequences given the discrepancy in number of items, and the matching of object's names. 
Hallucination rates vary markedly across models. Gemini Robotics ER 1.5 Preview exhibits the lowest hallucination rate (84\%), demonstrating the added advantage of visual grounding and faithfulness to image content. This shows the true benefit of Google's new embodied reasoning model even though it was not the best performer in either T or T+I condition. 
GPT-5.1 shows the highest rate (98\%), frequently imagining items that bear visual similarity to objects present in the scene or that are stereotypically associated with visible items (e.g., ``butter'' upon seeing ``bread'', or confusing a ``golf ball'' for a single ``white egg''). In GPT-5.1 around 40\% of the items were hallucinated. This is not merely a cosmetic error, in a real packing system, a hallucinated object would cause downstream planning failures. Providing an explicit list in the T+I condition is an effective mitigation, but it presupposes that such a list is available, which may not always be the case in the real-world. The divergence between visual grounding quality (where Gemini Robotics leads) and sequencing alignment (where it does not lead) further supports the conclusion that these are distinct capabilities that do not co-vary uniformly.

\subsection{Model Compliance and Required Assistance}
\label{sec:compliance}

A dimension of model behaviour critical for practical deployment is whether models adhere to the requested output format without additional guidance. We document three categories of non-compliance observed across our experiments.

\subsubsection{Box Misidentification}
Some models (GPT and Claude variants), specially in I condition, included the packing box itself as one of the objects to be packed when presented with image conditions. Gemini Robotics 1.5 ER Preview never mistook the wooden crate for an object which may reflect a stronger spatial understanding of the scene structure. This failure required adding an explicit system-prompt clarification:

\vspace{4pt}
\noindent\fbox{\parbox{0.95\columnwidth}{\small\itshape
``The wooden crate visible in the image is the box''}}
\vspace{4pt}

\subsubsection{Unsolicited Explanations and Caveats}
Despite instructions to return only a comma-separated list, several models consistently appended reasoning or disclaimers. Gemini Robotic 1.5 did not require any additional instruction. A representative example:

\vspace{4pt}
\noindent\fbox{\parbox{0.95\columnwidth}{\small\itshape
``The order follows the "heavy and sturdy at the bottom, light and fragile on top" principle to ensure no items are damaged''}}
\vspace{4pt}

This pattern is itself informative: models that verbalise correct packing heuristics can still produce sequences that violate those same heuristics, suggesting that stated reasoning does not reliably predict output behaviour. 
Mitigating this required reinforcing the output constraint as is present in the prompts in Section \ref{sec:prompt}.

\subsubsection{Partial Responses or Refusals}
In some cases, models refused or returned a partial list, which forced the creation of safety checks for sequence length.

\subsection{Discussion}
\label{sec:discussion}

The results in this section should be taken less as a ranking of which models perform best on the task of packing grocery items and more as an analysis of patterns among LLMs and VLMs. The more durable contribution of this work lies in three cross-cutting findings that emerge consistently across providers, model sizes, and prompt conditions, and that are unlikely to be overturned by incremental capability improvements alone.
 
\textbf{Implicit physical reasoning is partially present but structurally fragile.}
All best-performing models demonstrate a meaningful departure from random ordering ($\tau \approx 0.5$), confirming that LLMs and VLMs have internalised general packing heuristics from training data. However, this knowledge is fragile at the boundaries of the sequence. The first-item selection analysis reveals that even the highest-scoring models occasionally place crush-risk items at the bottom of the box, a decision that would be catastrophic in practice and that humans never make. This dissociation between global alignment and local correctness is a structural property of how these models represent physical knowledge: as statistical tendencies rather than enforced physical constraints. This finding holds regardless of which specific model is currently at the top of the leaderboard, and it motivates the need for constraint-enforcement mechanisms in any deployment of LLMs for physical task planning.
 
\textbf{Visual information is not unconditionally beneficial.}
The T+I condition outperforms T for the strongest models, but actively degrades performance for smaller or less capable ones (Haiku~4.5, GPT-5.4~mini, GPT-5.1 under T+I approach near-random alignment). This asymmetry is a practically significant finding: in a deployment context where model capability cannot be guaranteed or may degrade silently (e.g., due to API updates or model substitution), multimodal inputs could introduce a failure mode that text-only inputs would not. This argues for capability-gated multimodal input strategies and for evaluating visual grounding quality as a precondition for T+I deployment.
 
\textbf{Compliance and sequencing quality are independent dimensions.}
Our results reveal that a model's ability to produce well-ordered sequences and its willingness to follow output format constraints are largely orthogonal properties. Gemini Robotics~1.5, for instance, exhibits the lowest hallucination rate and the best compliance behaviour, yet does not lead on sequencing metrics. Conversely, models that verbalise correct packing heuristics (e.g., appending explanations like ``heavy items first'') can still produce sequences that violate those heuristics. For real-world deployment, both dimensions matter independently, and evaluation frameworks that measure only accuracy on the primary task will systematically underestimate integration complexity.

%% file: 5_conclusion.tex
\section{Conclusion}
\label{sec:conclusion}

We presented a systematic evaluation of leading LLMs and VLMs on a grocery box-packing sequencing task, benchmarked against human preferences across three prompt modalities: text-only, image-only, and text+image.  Humanoid robots operating in unstructured environments will inevitably face tasks of this kind where the correct action is not explicitly specified but must be inferred from physical common sense and human convention. Rather than asking which model is currently best, this work contributes a framework and set of findings about the nature of implicit physical reasoning in LLMs and VLMs: what these models get right, where they systematically fail, and what those failures imply for their safe integration into humanoid systems. 
 
Our central finding is that current frontier models have partially internalised human packing heuristics. Yet this global alignment conceals systematic failures at the boundaries of the sequence. Fragile objects such as bread and eggs are occasionally placed first by models that otherwise perform well, a decision that humans never make and that would cause physical damage in a real packing scenario. This illustrates a fundamental gap between statistical knowledge of packing conventions and reliable application of physical consequence reasoning. A second finding concerns the role of visual input. Adding images improves performance for capable models but actively degrades it for smaller ones. This asymmetry has direct implications for deployment: multimodal inputs are not unconditionally beneficial and may introduce failure modes in systems where model quality is uncertain or variable.

The compliance issues have direct practical implications. Models that require constant prompt reinforcement or post-processing impose a higher integration burden, even if their sequencing quality is higher (Gemini models, specially Robotic ER 1.5, were more low maintenance compared to the GPT family). Deployment in real packing systems would require fallback strategies for every non-compliant model, a non-trivial engineering overhead. This suggests that evaluation of LLMs/VLMs for task planning should go beyond accuracy metrics to include metrics on output reliability and instruction adherence.

The evaluation pipeline introduced here provide a reusable testbed for assessing these dimensions as models evolve.
Future work will include evaluation on open-weight models (e.g., the Llama family~\cite{touvron2023llamaopenefficientfoundation}) to establish reproducible baselines and to assess whether the physical reasoning capabilities observed here are achievable without proprietary infrastructure, and to larger and more varied item sets, dynamic packing scenarios (where the box is partially filled). We plan to investigate few-shot prompting and fine-tuning with human demonstrations as strategies for improving both alignment and compliance. We also identify local LLMs as an important direction: assessing whether the capabilities observed here in frontier systems are achievable in resource-constrained or on-device settings is essential for deployment in real robotic applications.